\pdfoutput=1
\documentclass[journal,twoside,web]{ieeecolor}
\usepackage{generic}
\usepackage{cite}
\usepackage{amsmath,amssymb,amsfonts}
\usepackage{graphicx}
\usepackage{booktabs}
\usepackage{multirow}
\usepackage{xcolor}
\usepackage{hyperref}
\hypersetup{hidelinks}
\usepackage{textcomp}
\newcommand{\Rset}{\mathbb{R}}
\newcommand{\sig}{\mathrm{sig}}
\DeclareMathOperator*{\argmin}{arg\,min}
\providecommand{\refname}{References}
\newcommand{\runin}[1]{\par\noindent\textbf{#1.}\hspace{0.5em}\ignorespaces}
\usepackage{etoolbox}
\makeatletter\patchcmd{\thebibliography}{plus pt}{plus 1pt}{}{}\makeatother
\makeatletter\patchcmd{\thebibliography}{\section*{\color{black}}}{\section*{References}}{}{}\makeatother
\makeatletter
\def\ps@headings{\def\@oddhead{\hfil\scriptsize\textsf{\thepage}}\def\@evenhead{\scriptsize\textsf{\thepage}\hfil}\def\@oddfoot{}\def\@evenfoot{}}
\def\ps@titlepagestyle{\def\@oddhead{\parbox[b]{0.9\textwidth}{\scriptsize\textsf{This work has been submitted to the IEEE for possible publication. Copyright may be transferred without notice, after which this version may no longer be accessible.}}\hfil\scriptsize\textsf{\thepage}}\def\@evenhead{}\def\@oddfoot{}\def\@evenfoot{}}
\makeatother
\begin{document}
\title{EndoChrono: Time-Anchored Gaussians\\ for Sequential 4D Reconstruction\\ From Endoscopic Video}
\author{Taoyu Wu, \IEEEmembership{Student Member, IEEE}, Yiyi Miao, Jiaxin Guo, \IEEEmembership{Member, IEEE}, Haoang Li, \IEEEmembership{Member, IEEE},\\ Limin Yu, Daniel S. Elson, Danail Stoyanov, \IEEEmembership{Fellow, IEEE}, and Baoru Huang, \IEEEmembership{Member, IEEE}
\thanks{T. Wu and Y. Miao are with the School of Computer Science and Informatics, University of Liverpool, Liverpool L69 3DR, U.K., and also with the Academy of Artificial Intelligence and Advanced Technology, Xi'an Jiaotong-Liverpool University, Suzhou 215123, China (e-mail: T.Wu31@liverpool.ac.uk; Y.Miao10@liverpool.ac.uk).}
\thanks{J. Guo is with the T Stone Robotics Institute and Hong Kong Centre for Logistics Robotics, The Chinese University of Hong Kong, Hong Kong SAR, China (e-mail: jiaxinguo@link.cuhk.edu.hk).}
\thanks{H. Li is with the Thrust of Robotics and Autonomous Systems and the Thrust of Intelligent Transportation, The Hong Kong University of Science and Technology (Guangzhou), Guangzhou 511453, China (e-mail: haoangli@hkust-gz.edu.cn).}
\thanks{L. Yu is with the Academy of Artificial Intelligence and Advanced Technology, Xi'an Jiaotong-Liverpool University, Suzhou 215123, China (e-mail: Limin.yu@xjtlu.edu.cn).}
\thanks{D. S. Elson is with the Hamlyn Centre for Robotic Surgery, Department of Surgery and Cancer, Imperial College London, London SW7 2AZ, U.K. (e-mail: daniel.elson@imperial.ac.uk).}
\thanks{D. Stoyanov is with the UCL Hawkes Institute and the Department of Computer Science, University College London, London WC1E 6BT, U.K. (e-mail: danail.stoyanov@ucl.ac.uk).}
\thanks{B. Huang is with the School of Computer Science and Informatics, University of Liverpool, Liverpool L69 3DR, U.K. (e-mail: Baoru.Huang@liverpool.ac.uk).}}
\IEEEaftertitletext{\vspace{-46pt}}
\maketitle

\begin{abstract}
Intraoperative navigation, augmented reality, and postoperative analysis call for deformable tissue states and endoscope trajectories reconstructed from endoscopic video. As the endoscope moves, respiration and tissue manipulation deform the scene, while instruments can temporarily occlude it. Reconstruction therefore requires both a scene representation that preserves earlier tissue states while capturing transient local changes, and reliable camera pose estimation despite nonrigid motion. Most pose-free deformable methods, however, overwrite earlier tissue states and force transient motion and illumination changes into shared deformation and static colors. During frame alignment, they can also attribute tissue and instrument motion to the camera. To address these challenges, we present EndoChrono, a pose-free sequential four-dimensional reconstruction method for color and depth endoscopic video. Its key idea is time anchoring: each Gaussian keeps its creation time as a fixed anchor time. First, time-anchored surface Gaussians measure the shared deformation field and visibility from their anchor times, so earlier tissue states are preserved as newer frames arrive. Second, local motion and radiance residuals vanishing at these anchor times absorb transient motion and illumination changes, with the radiance residuals fitted in a lightweight fixed-pose final refinement. Third, deformation-aware camera pose estimation supplies the poses for time anchoring, using rigid reprojection flow and down-weighting nonrigid motion measured in each incoming frame. Against eight pose-free methods on StereoMIS, EndoNeRF, and SurgTAP-3D, EndoChrono achieves state-of-the-art rendering quality and camera trajectory accuracy.
\end{abstract}

\vspace{-12pt}\begin{IEEEkeywords}
Deformable tissue, endoscopy, Gaussian splatting, surgical scene reconstruction.
\end{IEEEkeywords}
\section{Introduction}
\label{sec:introduction}
\begin{figure}[!t]
\centerline{\includegraphics[scale=0.5]{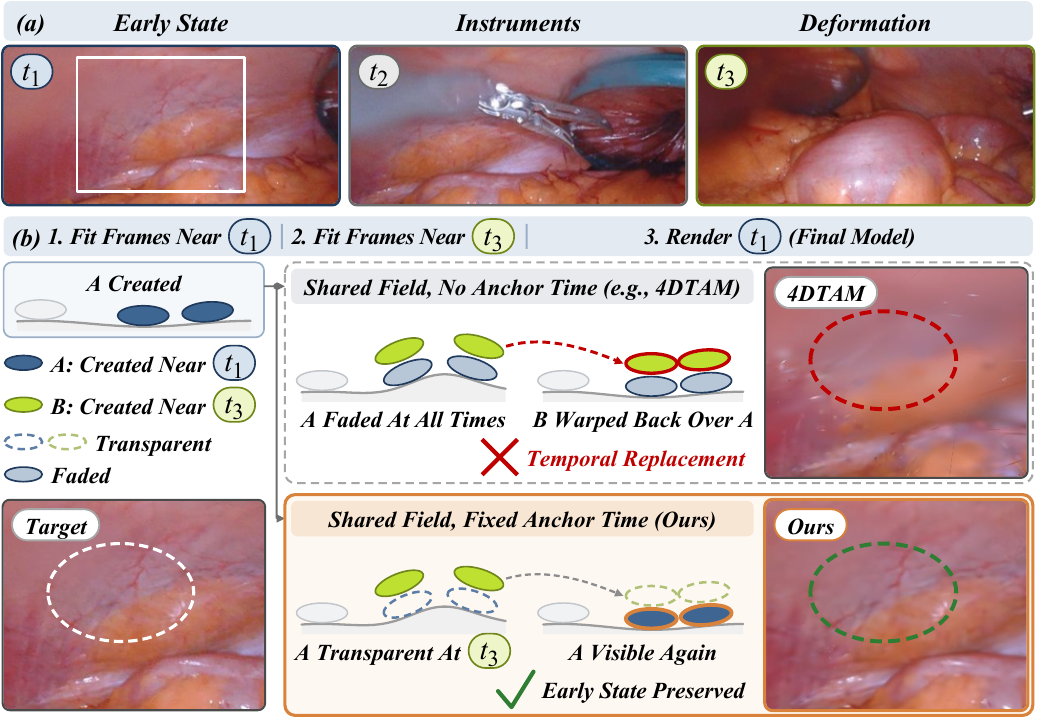}}
\caption{Temporal replacement and time anchoring on StereoMIS P1. (a) After instrument interaction ($t_2$) and tissue deformation ($t_3$), the final model must still render the early state at $t_1$. (b) Without an anchor time, fitting frames near $t_3$ fades the early Gaussians A at all times, and the shared deformation field warps the later Gaussians B back over A at $t_1$. With a fixed anchor time for each Gaussian, A and B turn transparent only away from their creation times. Gaussians are schematic. The white box in (a) marks the region shown in (b) at $t_1$: target and each method's rendering at its estimated pose.}
\label{fig:teaser}
\end{figure}

\IEEEPARstart{R}{econstructing} deformable tissue from endoscopic video is a key step toward computer-assisted minimally invasive surgery, from intraoperative navigation and augmented-reality registration of preoperative anatomy to postoperative analysis \cite{maierhein2013optical}. These applications impose two requirements. The reconstruction must reproduce the surgical scene at every observed time, because navigation overlays and postoperative analysis refer to earlier tissue states displaced by respiration or tissue manipulation (Fig.~\ref{fig:teaser}). Camera poses must be estimated from the video itself despite tissue and instrument motion, because external tracking hardware complicates the clinical workflow \cite{zhang2026sg3dgs} and structure from motion often fails under weak tissue texture and coaxial illumination \cite{zhang2026sg3dgs}.

Existing approaches meet only part of these requirements. Deformable neural fields \cite{wang2022neural, zha2023endosurf} and Gaussian splatting methods \cite{yang2024deform3dgs, huang2024endo4dgs, liu2025foundation, wu2025endowave} reconstruct nonrigid tissue with high fidelity, but optimize offline with known camera poses, mostly under a stationary endoscope \cite{shan20264d}. Many pose-free methods estimate camera motion and geometry jointly \cite{zhang2026sg3dgs, wang2024endogslam, huang2025advancing, wu2025endoflowslam}, and some separate moving regions from a static scene \cite{zheng2025wildgsslam, chen2026endomdslam}, yet all treat the scene as rigid. Recent pose-free deformable methods work sequentially, estimating the pose of each frame and updating a deforming scene as frames arrive \cite{shan2024ddsslam, matsuki20254dtam, li2024freedygs, shan2026nrgsslam, wang2026endo4dgslam, song2026track2map}.

Sequential reconstruction, however, raises an attribution problem. Incoming frames mix camera motion, tissue and instrument motion, and coaxial illumination changes, while most of these methods fit each frame into a scene whose deformation, opacity, and color are shared across time. Each observed change must therefore be attributed in three respects. First, \emph{which time}: fitting newer frames into the shared parameters rewrites what is rendered at earlier times, moving, fading, or replacing earlier Gaussians. We term this failure \emph{temporal replacement} (Fig.~\ref{fig:teaser}(b)), and avoiding it requires a fixed time reference for each Gaussian. Second, \emph{lasting or transient}: transient tissue motion forced into the shared deformation field, or coaxial illumination changes forced into one time-invariant color per Gaussian, perturb the reconstruction at other times, so both must be modeled locally in time. Third, \emph{camera or scene}: tissue and instrument motion violates the rigidity assumption of frame alignment, and attributing nonrigid motion to the camera causes drift. Avoiding this requires measuring nonrigid motion in each incoming frame.

\begin{figure*}[!t]
\centerline{\includegraphics[scale=0.5]{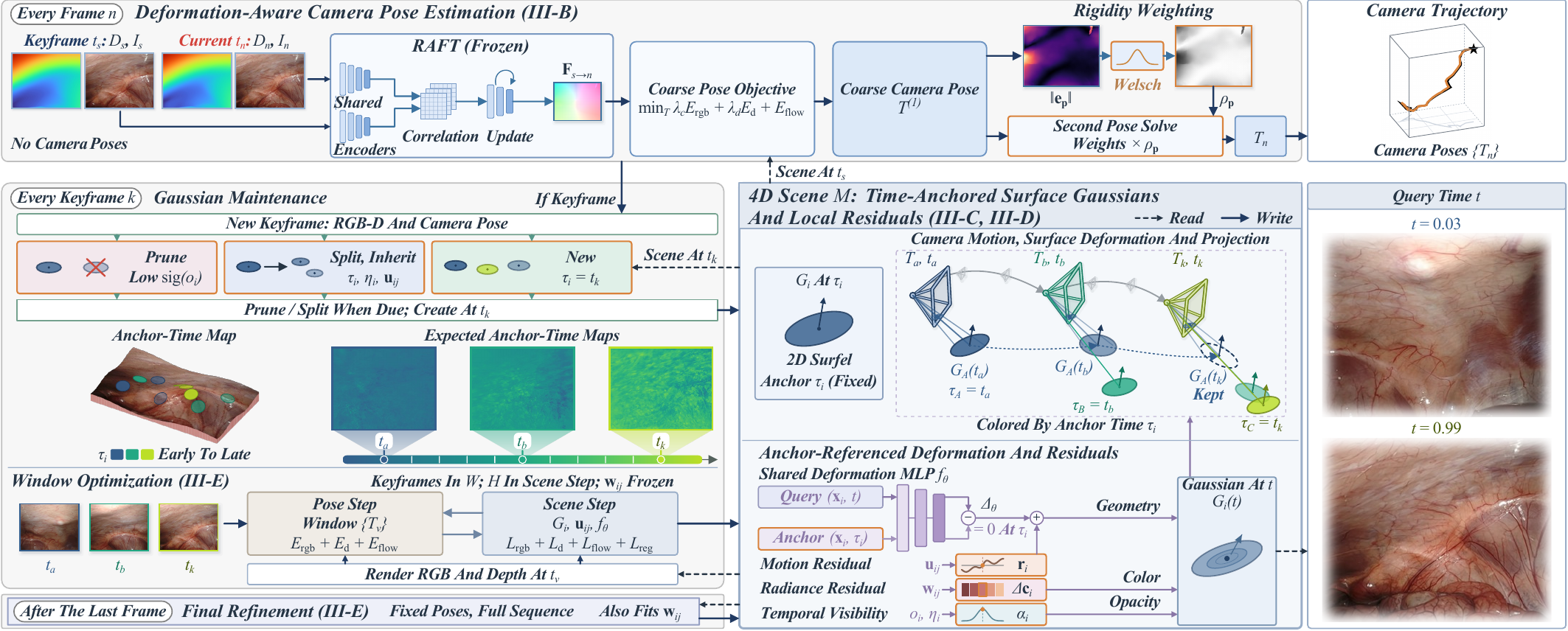}}
\caption{Overview of EndoChrono{}. From RGB-D frames without camera poses, EndoChrono sequentially estimates the camera trajectory and a 4D scene $\mathcal{M}$ that renders any observed time $t$. Deformation-aware camera pose estimation registers frame $n$ to the latest keyframe $s$ using the scene rendered at $t_s$ (dashed: reads of $\mathcal{M}$) and the flow $\mathbf{F}_{s\to n}$. The flow residual $\mathbf{e}_\mathbf{p}$ of a coarse pose $T^{(1)}$ gives a rigidity weight $\rho_\mathbf{p}$ that down-weights tissue and instrument motion in a second pass. Gaussian maintenance adds Gaussians at each new keyframe and splits or prunes them when due. Each Gaussian keeps its creation time $\tau_i$ as a fixed anchor, where $\Delta_\theta$, $\mathbf{r}_i$, and $\Delta\mathbf{c}_i$ vanish and $\alpha_i$ peaks, so the Gaussian created at $t_a$ is kept and only turns transparent at $t_b$ and $t_k$. Window optimization alternates pose and scene steps over the window $\mathcal{W}$, with earlier keyframes $\mathcal{H}$ in the scene step, and a fixed-pose final refinement also fits the radiance residuals $\mathbf{w}_{ij}$ across the sequence. Orange outlines mark where $\tau_i$ and $\rho_\mathbf{p}$ enter. Colors and expected anchor-time maps encode anchor time from early to late. Trajectory: ground truth (black), ours (orange), start (star).}
\label{fig:overview}
\end{figure*}

We propose EndoChrono, a pose-free sequential four-dimensional (4D) reconstruction method for color and estimated depth (RGB-D) endoscopic video (Fig.~\ref{fig:overview}). Its key idea is time anchoring: each Gaussian measures the shared deformation field from its fixed creation time, where its visibility peaks and its local residuals vanish. Camera pose estimation is decoupled from nonrigid motion. Our contributions follow:
\begin{itemize}
\item We propose \textbf{time-anchored surface Gaussians}, which keep each Gaussian's creation time as a fixed anchor time $\tau_i$, the single reference for the shared deformation field, visibility, seeding, and pruning. Newer frames thus make an earlier Gaussian transparent away from its anchor time instead of moving, fading, or replacing it at that time.
\item We design \textbf{local motion and radiance residuals} that vanish at each Gaussian's anchor time to absorb transient tissue motion and coaxial illumination changes, and fit the radiance residuals alongside the scene across the sequence in a lightweight fixed-pose final refinement.
\item We introduce \textbf{deformation-aware camera pose estimation} to supply the poses the reconstruction needs, constraining each pose with rigid reprojection flow and noise-scaled depth, and suppressing tissue and instrument motion via a per-frame flow-residual rigidity weight.
\item We conduct extensive experiments against eight pose-free methods on StereoMIS \cite{hayoz2023learning}, EndoNeRF \cite{wang2022neural}, and nine laparoscopic clips that we curate from \mbox{SurgTAP-3D}~\cite{guo2026surgtap3d}. EndoChrono achieves the highest test-view peak signal-to-noise ratio (PSNR) on all three datasets. On StereoMIS, it surpasses the strongest baseline by 4.31~dB in mean PSNR and attains the lowest mean absolute trajectory error (ATE).
\end{itemize}

\section{Related Work}
\label{sec:related}

\subsection{Known-Pose Deformable Tissue Reconstruction}
EndoNeRF \cite{wang2022neural} adapted neural radiance fields to deformable surgical scenes, followed by neural surface representations \cite{zha2023endosurf} and Gaussian splatting methods that model tissue nonrigidity with deformation networks, motion bases, or Gaussian life cycles \cite{huang2024endo4dgs, yang2024deform3dgs, liu2025foundation, shan2025deformable, wu2025endowave}. General dynamic-scene methods further learn a temporal center and motion per primitive \cite{li2024spacetime, wang2025freetimegs}. All of these methods fit the frames jointly and offline with known camera poses, in surgery mostly under a stationary endoscope, and Local-EndoGS \cite{shan20264d} extends them to a moving endoscope by fitting one canonical model per temporal window in turn, still with known poses. EndoChrono instead estimates the poses itself and processes frames sequentially, so each update must preserve the tissue states reconstructed before it.

\subsection{Pose-Free Reconstruction in Endoscopy}
Pose-free Gaussian splatting pipelines \cite{matsuki2024gaussian, cheng2025s3pogs} have been adapted to endoscopy \cite{zhang2026sg3dgs, wang2024endogslam, huang2025advancing}, and EndoFlow-SLAM \cite{wu2025endoflowslam} adds optical-flow constraints under a rigid-scene assumption. Motion-aware methods down-weight nonrigid regions during pose estimation \cite{hayoz2023learning} or separate moving distractors \cite{zheng2025wildgsslam} or debris and water \cite{chen2026endomdslam} from a static scene model, but none of them reconstructs deforming tissue.

Pose-free deformable methods estimate the trajectory together with time-varying geometry, modeled by a shared time-conditioned deformation field (over a neural implicit field \cite{shan2024ddsslam} or over Gaussians \cite{matsuki20254dtam, wang2026endo4dgslam}) or by temporal bases attached to each Gaussian \cite{shan2026nrgsslam, li2024freedygs}. Flow4DGS-SLAM \cite{wang2026flow4dgsslam} instead adds a temporal opacity with learned means for dynamic Gaussians. In sequential fitting, newer frames can degrade earlier states, and most of these methods limit this during optimization by replaying past frames, optimizing only time-local bases, freezing expired bases, or pruning by historical importance \cite{matsuki20254dtam, li2024freedygs, shan2026nrgsslam, wang2026endo4dgslam}. EndoChrono also addresses this degradation in the representation itself: each Gaussian measures the shared deformation field and its visibility from its fixed creation time, where its offset vanishes and its opacity peaks (Fig.~\ref{fig:teaser}(b)).

For pose estimation, recent methods down-weight or mask nonrigid regions using deformation cues from the scene model \cite{shan2026nrgsslam, wang2026endo4dgslam}, or gate pose updates by the coherence of tracked motion \cite{song2026track2map}. The released implementation of Track2Map keeps only the current tissue state, so earlier times cannot be rendered again. EndoChrono measures rigidity in each incoming frame and keeps all observed states renderable.
\space
\section{Methodology}
\label{sec:method}

\subsection{Problem Formulation, Overview, and Representation}
\label{sec:overview}
\runin{Problem Formulation}
We consider an endoscopic video of $N$ frames without camera poses, where each frame $n\in\{1,\dots,N\}$ provides an RGB image $I_n\in\Rset^{H_I\times W_I\times 3}$, a depth map $D_n\in\Rset^{H_I\times W_I}$, and a normalized timestamp $t_n=(n-1)/N\in[0,1)$. Processing frames sequentially, we reconstruct a continuous 4D scene representation $\mathcal{M}$ and estimate each world-to-camera pose $T_n\in\mathrm{SE}(3)$ such that the differentiable rendering $\mathcal{R}$ reproduces the surgical scene across all observed times:
\begin{equation}
\mathcal{R}\bigl(\mathcal{M},T_n,t_n\bigr)\approx\bigl(I_n,D_n\bigr),\qquad n=1,\dots,N.
\label{eq:goal}
\end{equation}

\runin{System Overview}
Fig.~\ref{fig:overview} summarizes the pipeline. The first frame defines the world coordinate system and initializes $\mathcal{M}$. Each subsequent frame $n$ is registered to the latest keyframe $s$ by deformation-aware camera pose estimation (\mbox{Section~\ref{sec:pose_est}}). Under time anchoring, every Gaussian keeps a fixed anchor time $\tau_i$ (\mbox{Section~\ref{sec:anchor}}) and local residuals that vanish at $\tau_i$ (\mbox{Section~\ref{sec:residual}}). Each keyframe enters a sliding window $\mathcal{W}$, where Gaussian maintenance seeds, splits, and prunes Gaussians, and window optimization alternates pose and scene updates, followed by a lightweight fixed-pose final refinement across the~\mbox{sequence}~(\mbox{Section~\ref{sec:optimization}}).

\runin{Preliminaries}
We model the surgical scene with 2D Gaussian surfels \cite{huang20242d} (hereafter Gaussians) coupled to a shared coordinate deformation field \cite{yang2024deformable}. Each Gaussian $\mathcal{G}_i$ carries a center $\mathbf{x}_i\in\Rset^3$, a unit quaternion $\mathbf{q}_i$, two tangent log-scales $\boldsymbol{\ell}_i\in\Rset^2$, a base opacity logit $o_i\in\Rset$, and a view-independent base color $\mathbf{c}_i\in\Rset^3$. A shared multilayer perceptron (MLP) $f_\theta(\mathbf{x},t)$ maps a center and a query time to position, rotation, and log-scale outputs $(f_\theta^{\mathbf{x}},f_\theta^{\mathbf{q}},f_\theta^{\boldsymbol{\ell}})$, which deformable Gaussians \cite{yang2024deformable} add to the stored parameters. Under pose $T$ at time $t$, ray-surfel intersection for the surfel with center $\mathbf{x}_i(t)$, orientation $\mathbf{q}_i(t)$, and tangent scales $\mathbf{s}_i(t)$ in \eqref{eq:deformed_state} yields depth $d_i(\mathbf{p})$ and Gaussian kernel value $K_i(\mathbf{p})$ at pixel $\mathbf{p}$, and front-to-back $\alpha$-blending with opacity $\alpha_i(t)$ and color $\mathbf{c}_i(t)$ renders color and depth:
\begin{equation}
\begin{aligned}
C(\mathbf{p})&=\sum_i \mathbf{c}_i(t)\,\beta_i(\mathbf{p}),\\
\hat{D}(\mathbf{p})&=\frac{1}{A(\mathbf{p})}\sum_i d_i(\mathbf{p})\,\beta_i(\mathbf{p}),\\
\beta_i(\mathbf{p})&=\alpha_i(t)\,K_i(\mathbf{p})\prod_{j<i}\bigl(1-\alpha_j(t)\,K_j(\mathbf{p})\bigr),
\end{aligned}
\label{eq:render}
\end{equation}
where $\beta_i(\mathbf{p})$ is the blending weight of $\mathcal{G}_i$ at pixel $\mathbf{p}$ and $A(\mathbf{p})=\sum_i \beta_i(\mathbf{p})$ is the accumulated opacity.

\runin{Time-Anchored Scene Representation}
Each Gaussian $\mathcal{G}_i$ also carries a fixed anchor time $\tau_i$ (Section~\ref{sec:anchor}). In \eqref{eq:render}, $\alpha_i(t)$ is $\sig(o_i)$ scaled by a temporal visibility support centered at $\tau_i$ \eqref{eq:support}, and $\mathbf{c}_i(t)$ adds a local radiance residual $\Delta\mathbf{c}_i(t)$ to $\mathbf{c}_i$ \eqref{eq:tcolour}. At query time $t$, the deformed geometry of $\mathcal{G}_i$ is
\begin{equation}
\begin{aligned}
\mathbf{x}_i(t)&=\mathbf{x}_i+\Delta_\theta^{\mathbf{x}}(\mathbf{x}_i,t;\tau_i)+\mathbf{r}_i(t),\\
\mathbf{q}_i(t)&=\frac{\mathbf{q}_i+\Delta_\theta^{\mathbf{q}}(\mathbf{x}_i,t;\tau_i)}{\bigl\|\mathbf{q}_i+\Delta_\theta^{\mathbf{q}}(\mathbf{x}_i,t;\tau_i)\bigr\|_2},\\
\mathbf{s}_i(t)&=\exp\!\bigl(\boldsymbol{\ell}_i+\Delta_\theta^{\boldsymbol{\ell}}(\mathbf{x}_i,t;\tau_i)\bigr),
\end{aligned}
\label{eq:deformed_state}
\end{equation}
where $\Delta_\theta$ is the output of $f_\theta$ minus its value at $\tau_i$ \eqref{eq:barw} and $\mathbf{r}_i(t)$ is a local motion residual \eqref{eq:residual}. Both vanish at $t=\tau_i$, where the geometry of $\mathcal{G}_i$ equals its stored parameters.

\subsection{Deformation-Aware Camera Pose Estimation}
\label{sec:pose_est}
Each incoming frame is registered before the scene is updated. Direct alignment, however, attributes all image motion to the camera, including tissue deformation and moving instruments. Flow-based trackers learn per-pixel confidence weights \cite{hayoz2023learning} or threshold the residual of an ego-motion fit into binary masks \cite{wang2026flow4dgsslam}. We instead measure rigidity in each incoming frame without learned weights or thresholds: the flow residual of a coarse pose continuously down-weights pixels that rigid camera motion cannot explain, while image-to-image rigid reprojection flow constrains the pose alongside photometric and noise-scaled depth alignment.

\runin{Photometric, Depth, and Rigid-Flow Terms}
Let $s$ denote the latest keyframe, with pose $T_s$ and timestamp $t_s$. A frozen RAFT network \cite{teed2020raft} computes forward flow $\mathbf{F}_{s\to n}$ and backward flow $\mathbf{F}_{n\to s}$ between $I_s$ and $I_n$, whose forward-backward consistency gives a confidence $\omega_\mathbf{p}$ on each valid pixel and suppresses occluded pixels. With $\mathcal{M}$ fixed and rendered at $t_s$ to produce $(C,\hat{D})$, three terms constrain a candidate pose $T$ of frame $n$. The photometric and depth terms compare the rendering with frame $n$:
\begin{equation}
\begin{aligned}
E_{\mathrm{rgb}}(T)&=\frac{\sum_{\mathbf{p}}w^{c}_\mathbf{p}\,\bigl\|C(\mathbf{p})-I_n(\mathbf{p})\bigr\|_1}{\sum_{\mathbf{p}}w^{c}_\mathbf{p}},\\
E_{\mathrm{d}}(T)&=\frac{\sum_{\mathbf{p}}w^{d}_\mathbf{p}\,\ell_{\mathrm{d}}(\mathbf{p})}{\sum_{\mathbf{p}}w^{d}_\mathbf{p}},
\end{aligned}
\label{eq:pose_terms}
\end{equation}
where the weights $w^{c}_\mathbf{p}$ and $w^{d}_\mathbf{p}$ combine pixel confidence with the accumulated opacity $A(\mathbf{p})$, and $w^{c}_\mathbf{p}$ is nonzero only on high-gradient, unsaturated pixels so that specular highlights moving with the coaxial light source do not bias alignment. Because depth uncertainty grows with distance, the depth loss $\ell_{\mathrm{d}}$ is a Huber loss scaled by a per-pixel noise level $\sigma_z(\mathbf{p})$ that increases with $D_n(\mathbf{p})$:
\begin{equation}
\ell_{\mathrm{d}}(\mathbf{p})=\sigma_z(\mathbf{p})\begin{cases}
\tfrac{1}{2}\tilde{r}_{\mathrm{d}}(\mathbf{p})^2, & |\tilde{r}_{\mathrm{d}}(\mathbf{p})|\le 1,\\[2pt]
|\tilde{r}_{\mathrm{d}}(\mathbf{p})|-\tfrac{1}{2}, & |\tilde{r}_{\mathrm{d}}(\mathbf{p})|>1,
\end{cases}
\label{eq:depth_huber}
\end{equation}
where $\tilde{r}_{\mathrm{d}}(\mathbf{p})=(\hat{D}(\mathbf{p})-D_n(\mathbf{p}))/\sigma_z(\mathbf{p})$ is the standardized residual, with depth in meters. Uncertain distant measurements thus receive lower weight in the quadratic region, while large residuals at occlusion boundaries have bounded influence.

Whereas $E_{\mathrm{rgb}}$ and $E_{\mathrm{d}}$ constrain $T$ only where $\mathcal{M}$ already covers the view, the rigid-flow term $E_{\mathrm{flow}}$ provides an image-to-image constraint from valid correspondences between the two frames, including regions that $\mathcal{M}$ does not yet cover. It penalizes the discrepancy $\mathbf{e}_\mathbf{p}(T)$ between rigid camera reprojection and observed optical flow:
\begin{equation}
\begin{aligned}
E_{\mathrm{flow}}(T)&=\frac{\sum_{\mathbf{p}}\omega_\mathbf{p}\,\bigl\|\mathbf{S}^{-1}\mathbf{e}_\mathbf{p}(T)\bigr\|_1}{\sum_\mathbf{p}\omega_\mathbf{p}},\\
\mathbf{e}_\mathbf{p}(T)&=\pi(T\,\mathbf{X}_\mathbf{p})-\mathbf{p}-\mathbf{F}_{s\to n}(\mathbf{p}),
\end{aligned}
\label{eq:flow}
\end{equation}
where $\mathbf{X}_\mathbf{p}$ is the 3D point back-projected from pixel $\mathbf{p}$ of keyframe $s$ with $D_s(\mathbf{p})$ and $T_s$, $\pi(\cdot)$ projects 3D points to image pixels, and $\mathbf{S}=\mathrm{diag}(W_I,H_I)$ normalizes coordinates. At $T=T_s$, $\mathbf{e}_\mathbf{p}(T_s)=-\mathbf{F}_{s\to n}(\mathbf{p})$, so $E_{\mathrm{flow}}(T_s)$ is the mean normalized observed flow. When $E_{\mathrm{flow}}(T_s)\ge\gamma$, we instead render $(C,\hat{D})$ for $E_{\mathrm{rgb}}$ and $E_{\mathrm{d}}$ on anchor-time geometry ($\Delta_\theta=\mathbf{0}$, $\mathbf{r}_i=\mathbf{0}$) with opacities $\alpha_i(t_s)$, so that offsets fitted to recent keyframes cannot absorb large camera motion.

\runin{Pose Objective and Two-Pass Rigidity Weighting}
The pose is the only variable optimized over the three terms:
\begin{equation}
T_n=\argmin_{T\in\mathrm{SE}(3)}\;\lambda_{c}E_{\mathrm{rgb}}(T)+\lambda_{d}E_{\mathrm{d}}(T)+E_{\mathrm{flow}}(T),
\label{eq:pose_obj}
\end{equation}
where $\lambda_c$ and $\lambda_d$ are weights. We solve \eqref{eq:pose_obj} in two passes. The first pass yields a coarse pose $T^{(1)}$, whose flow residual $\mathbf{e}_\mathbf{p}(T^{(1)})$ isolates pixel motion not explained by rigid camera motion. In the second pass, each flow weight $\omega_\mathbf{p}$ is multiplied by a Welsch rigidity weight \cite{holland1977robust},
\begin{equation}
\rho_\mathbf{p}=\exp\!\Bigl(-\frac{\|\mathbf{e}_\mathbf{p}(T^{(1)})\|_2^2}{2\hat{\kappa}^2}\Bigr),
\label{eq:rigidity}
\end{equation}
where $\hat{\kappa}$ is a robust scale estimated from the median absolute deviation of $\|\mathbf{e}_\mathbf{p}(T^{(1)})\|_2$. The terms $E_{\mathrm{rgb}}$ and $E_{\mathrm{d}}$ are likewise reweighted on frame $n$ using the backward flow $\mathbf{F}_{n\to s}$, and \eqref{eq:pose_obj} is solved again from $T^{(1)}$ to give $T_n$. Pose estimation thus continuously down-weights deforming tissue and moving instruments, while both remain in the reconstructed 4D scene.

\subsection{Time-Anchored Surface Gaussians}
\label{sec:anchor}
\begin{figure}[!t]
\centerline{\includegraphics[scale=0.5]{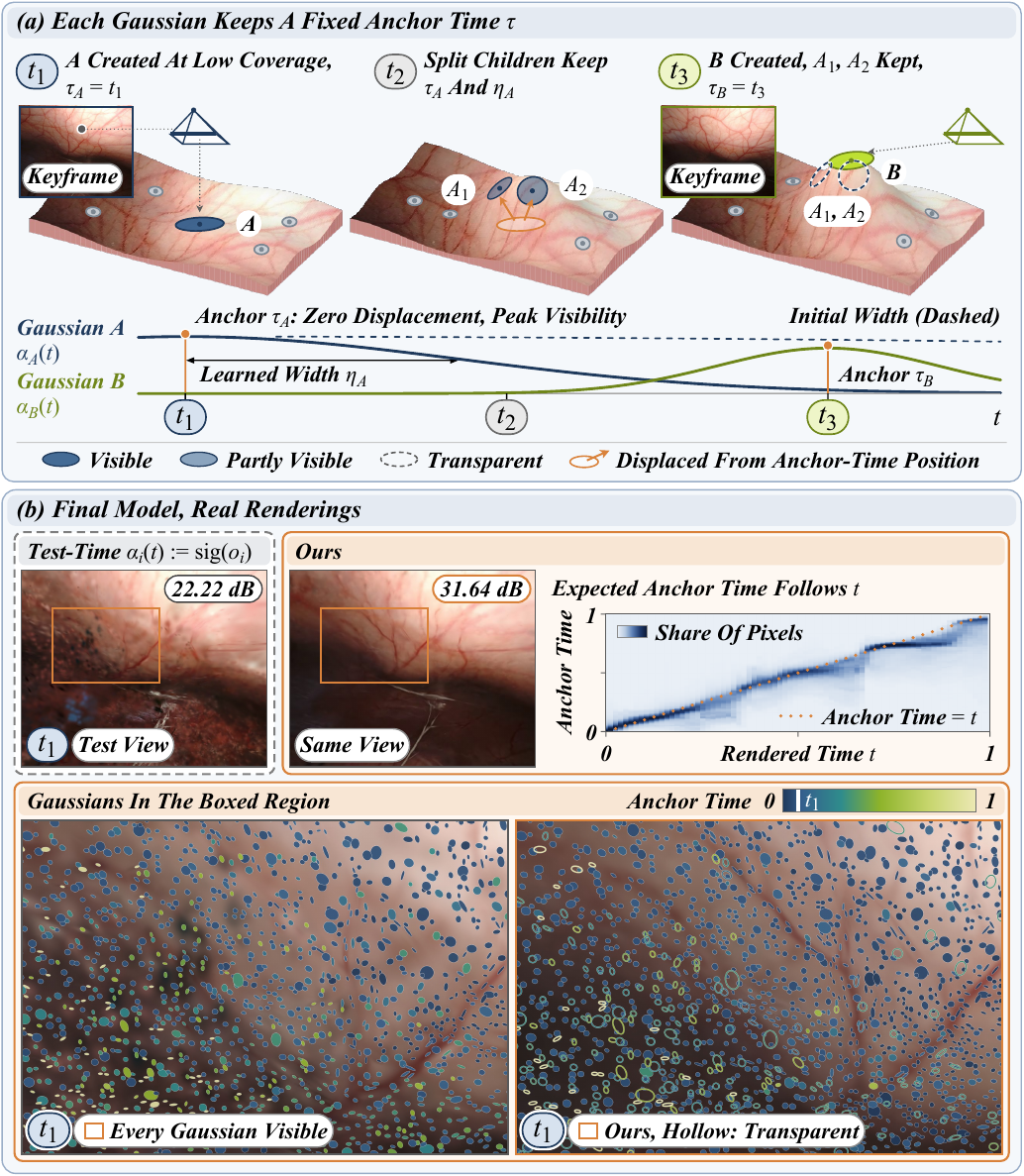}}
\caption{Fixed anchor time over the life cycle of each Gaussian. (a)~Schematic. Gaussian A is created at $t_1$ where coverage is low, so $\tau_A=t_1$. At $t_2$, its split children $A_1$ and $A_2$ inherit $\tau_A$ and $\eta_A$. At $t_3$, they are transparent but kept, and B is created at $\tau_B=t_3$. Each temporal visibility $\alpha_i(t)$ peaks at its anchor time. (b)~StereoMIS P2\_6. Top: a test view near $t_1$ rendered by our final model with and without $\alpha_i(t):=\sig(o_i)$ (PSNR in dB), and the share of pixels (color) at each expected anchor time $\sum_i \beta_i(\mathbf{p})\tau_i/A(\mathbf{p})$ for every rendered time $t$. Bottom: Gaussians in the boxed region, colored by anchor time. With $\alpha_i(t):=\sig(o_i)$, Gaussians anchored at other times also cover tissue (left); in ours, they stay in the map but are transparent (hollow, right).}
\label{fig:anchor}
\end{figure}

Temporal replacement occurs because a conventional Gaussian carries no fixed record of its observation time: updating $f_\theta$ on new keyframes moves it at its original time, its single opacity fades at all times once it disagrees with newer frames, and newly seeded Gaussians warp backward through $f_\theta$ to overwrite early views. Time anchoring therefore assigns every Gaussian a fixed anchor time $\tau_i$ that handles each mechanism: it defines the zero-deformation state, centers the temporal visibility, and sets the time at which seeding and pruning are evaluated (Fig.~\ref{fig:anchor}). Because $\tau_i$ is fixed rather than learned, window updates cannot pull it toward newer frames, and all three roles stay at the observation that created the Gaussian.

\runin{Anchor-Referenced Shared Deformation}
Every Gaussian seeded from keyframe $k$ is assigned the anchor time $\tau_i=t_k$, which remains fixed and is inherited by split children. The anchor time serves as the zero-deformation reference of the shared deformation field $f_\theta$:
\begin{equation}
\Delta_\theta(\mathbf{x}_i,t;\tau_i)=f_\theta(\mathbf{x}_i,t)-f_\theta(\mathbf{x}_i,\tau_i),
\label{eq:barw}
\end{equation}
taken separately for the position, rotation, and log-scale outputs to give $\Delta_\theta^{\mathbf{x}}$, $\Delta_\theta^{\mathbf{q}}$, and $\Delta_\theta^{\boldsymbol{\ell}}$ in \eqref{eq:deformed_state}. Because $\Delta_\theta(\mathbf{x}_i,\tau_i;\tau_i)$ is zero for any $\theta$, updating $f_\theta$ on later keyframes leaves each Gaussian's geometry unchanged at $\tau_i$. Subtracting the value at $\tau_i$ also cancels any time-invariant component of $f_\theta$, and continuity of $f_\theta$ gives similar offsets to Gaussians close in both $\mathbf{x}_i$ and $\tau_i$, which describe nearby tissue.

\runin{Anchor-Centered Temporal Visibility Support}
Anchored geometry fixes where a Gaussian lies at $\tau_i$ but does not control how long it stays visible: with a time-invariant opacity $\alpha_i(t)=\sig(o_i)$, disagreement on later keyframes drives $o_i$ down and fades the Gaussian even at $\tau_i$. We thus modulate opacity with a Gaussian-shaped temporal visibility support centered at $\tau_i$:
\begin{equation}
\alpha_i(t)=\sig(o_i)\,\exp\!\Bigl(-\frac{(t-\tau_i)^2}{2\eta_i^2}\Bigr),
\label{eq:support}
\end{equation}
where $\sig(\cdot)$ is the logistic sigmoid and $\eta_i>0$ is a learnable temporal width initialized wider than the sequence to limit attenuation far from $\tau_i$. When a Gaussian disagrees with keyframes away from $\tau_i$ because of instrument occlusion or tissue deformation that the deformed Gaussian cannot follow, photometric and depth gradients contract $\eta_i$, making it transparent at distant times while preserving $\alpha_i(\tau_i)=\sig(o_i)$. Together with the anchor-referenced deformation \eqref{eq:barw}, separating how long a Gaussian stays visible ($\eta_i$) from how opaque it is at its own time ($o_i$) removes the conflict between early and late views that drives temporal replacement. Contraction is driven by disagreement rather than by elapsed time: window optimization supervises each Gaussian on keyframes away from $\tau_i$ and ties its motion across them (Section~\mbox{\ref{sec:optimization}}), so $\eta_i$ contracts only where the deformed Gaussian cannot follow the tissue, as under instrument occlusion.

\runin{Anchor-Time Gaussian Maintenance}
As keyframe $k$ enters $\mathcal{W}$, accumulated opacity $A(\mathbf{p})$ is rendered at $t_k$, and under-covered pixels, where camera motion reveals new tissue or contracted visibility supports leave gaps, seed new Gaussians at $\tau_i=t_k$, back-projected from $D_k$ with $T_k$ and colored from $I_k$, so at $t_k$ they start on the observed surface for any $\theta$. At periodic maintenance steps (Section~\mbox{\ref{sec:optimization}}), Gaussians with excessive screen-space size or high blending-weighted photometric error are split into children that replace them and inherit $\tau_i$, $\eta_i$, and the motion-residual coefficients (Section~\mbox{\ref{sec:residual}}). Opacity pruning tests only $\sig(o_i)$, removing Gaussians faint at their anchor time while retaining earlier ones that are transparent in current views yet still render views near $\tau_i$.

\subsection{Local Motion and Radiance Residuals}
\label{sec:residual}
Global deformation and static appearance cannot absorb transient local changes. The shared field $f_\theta$ and base color $\mathbf{c}_i$ capture coherent low-frequency tissue motion and base reflectance, but forcing transient local deformation and illumination changes from the moving coaxial light into them perturbs the reconstruction at other times. Each Gaussian thus carries spline-based local motion and radiance residuals that vanish at $t=\tau_i$, preserving its anchor-time state.

\runin{Local Motion Residual}
The local motion residual in \eqref{eq:deformed_state} uses uniform cubic B-splines $\{B_j(t)\}$ with knot spacing $h$:
\begin{equation}
\mathbf{r}_i(t)=\tanh\!\Bigl(\frac{t-\tau_i}{h}\Bigr)\sum_j B_j(t)\,\mathbf{u}_{ij},
\label{eq:residual}
\end{equation}
where $\mathbf{u}_{ij}\in\Rset^3$ are zero-initialized coefficients. The $\tanh$ factor enforces $\mathbf{r}_i(\tau_i)=\mathbf{0}$. Because only coefficients whose basis support overlaps the time span of $\mathcal{W}$ are updated, each window update affects $\mathbf{r}_i(t)$ only within a bounded neighborhood of that span.

\runin{Local Radiance Residual}
Coaxial illumination changes are modeled by a radiance residual $\Delta\mathbf{c}_i(t)$ that follows \eqref{eq:residual}, with $\mathbf{u}_{ij}$ replaced by zero-initialized coefficients $\mathbf{w}_{ij}\in\Rset^3$:
\begin{equation}
\mathbf{c}_i(t)=\max\bigl(\mathbf{0},\,\mathbf{c}_i+\Delta\mathbf{c}_i(t)\bigr).
\label{eq:tcolour}
\end{equation}
Since $\Delta\mathbf{c}_i(\tau_i)=\mathbf{0}$, the anchor-time color is unchanged. To prevent the radiance residuals from drifting as the sliding window advances, we optimize $\mathbf{w}_{ij}$ only during final refinement (Section~\mbox{\ref{sec:optimization}}).

\begin{table*}[!t]
\caption{Rendering Quality and Camera Trajectory Accuracy on StereoMIS. ``--'': not computable from the method's output.}
\label{tab:sota}
\centering
\setlength{\tabcolsep}{4pt}
\scriptsize
\begin{tabular}{@{}llccccccccccc@{}}
\toprule
 & & & \multicolumn{3}{c}{Test views} & \multicolumn{3}{c}{Training views} & \multicolumn{2}{c}{ATE (mm)$\downarrow$} & \multicolumn{2}{c}{RPE$\downarrow$}\\
\cmidrule(lr){4-6}\cmidrule(lr){7-9}\cmidrule(lr){10-11}\cmidrule(lr){12-13}
Method & Input & Final refinement & PSNR (dB)$\uparrow$ & SSIM$\uparrow$ & LPIPS$\downarrow$ & PSNR (dB)$\uparrow$ & SSIM$\uparrow$ & LPIPS$\downarrow$ & Sim(3) & SE(3) & mm & deg\\
\midrule
\multicolumn{13}{@{}l}{\emph{General scenes}}\\
MonoGS \cite{matsuki2024gaussian} & RGB-D & \checkmark & 22.07 & 0.705 & 0.462 & 19.35 & 0.656 & 0.468 & 13.42 & 28.11 & 6.32 & 3.25\\
S3PO-GS \cite{cheng2025s3pogs} & RGB & \checkmark & 21.87 & 0.706 & 0.455 & 20.32 & 0.669 & 0.455 & 8.48 & 375.1 & -- & --\\
WildGS-SLAM \cite{zheng2025wildgsslam} & RGB & \checkmark & 21.77 & 0.732 & 0.340 & 23.73 & 0.736 & 0.343 & \underline{4.17} & 79.42 & 2.42 & 1.24\\
4DTAM \cite{matsuki20254dtam} & RGB-D & \checkmark & 24.96 & 0.734 & 0.453 & 23.22 & 0.697 & 0.454 & 11.06 & 16.57 & 2.22 & 2.51\\
\multicolumn{13}{@{}l}{\emph{Endoscopy}}\\
EndoGSLAM \cite{wang2024endogslam} & RGB-D & $\times$ & 15.93 & 0.534 & 0.427 & 16.60 & 0.576 & 0.399 & 18.13 & 37.22 & 4.94 & 7.82\\
Endo-2DTAM \cite{huang2025advancing} & RGB-D & $\times$ & 12.56 & 0.464 & 0.469 & 16.41 & 0.563 & 0.415 & 19.38 & 46.65 & 9.77 & 10.94\\
DDS-SLAM \cite{shan2024ddsslam} & RGB-D & $\times$ & 17.33 & 0.302 & 0.843 & 17.38 & 0.304 & 0.841 & 14.18 & 32.45 & 4.14 & 1.23\\
Track2Map \cite{song2026track2map} & RGB-D & $\times$ & 23.90 & 0.756 & 0.282 & 26.17 & \underline{0.810} & \underline{0.262} & 5.77 & \underline{7.90} & \underline{1.48} & \underline{0.81}\\
\midrule
EndoChrono before refinement & RGB-D & $\times$ & \underline{26.76} & \underline{0.780} & \underline{0.271} & \underline{27.63} & 0.800 & 0.265 & \textbf{3.26} & \textbf{3.52} & \textbf{0.91} & \textbf{0.54}\\
EndoChrono (ours) & RGB-D & \checkmark & \textbf{29.27} & \textbf{0.827} & \textbf{0.227} & \textbf{31.01} & \textbf{0.859} & \textbf{0.217} & \textbf{3.26} & \textbf{3.52} & \textbf{0.91} & \textbf{0.54}\\
\bottomrule
\end{tabular}
\vspace{-7pt}\end{table*}

\begin{table*}[!t]
\caption{Per-Sequence Test-View PSNR and Sim(3) ATE on StereoMIS. ``--'': the method fails on this sequence.}
\label{tab:sota_perclip}
\centering
\setlength{\tabcolsep}{1.5pt}
\renewcommand{\arraystretch}{0.95}
\scriptsize
\begin{tabular}{@{}l@{\hspace{6pt}}cccccccccccc@{\hspace{10pt}}cccccccccccc@{}}
\toprule
 & \multicolumn{12}{c}{PSNR (dB)$\uparrow$} & \multicolumn{12}{c}{Sim(3) ATE (mm)$\downarrow$}\\
\cmidrule(r{6pt}){2-13}\cmidrule(l){14-25}
 & P1 & P2\_0 & P2\_1 & P2\_2 & P2\_3 & P2\_4 & P2\_5 & P2\_6 & P2\_7 & P2\_8 & P3 & Mean & P1 & P2\_0 & P2\_1 & P2\_2 & P2\_3 & P2\_4 & P2\_5 & P2\_6 & P2\_7 & P2\_8 & P3 & Mean\\
\midrule
MonoGS \cite{matsuki2024gaussian} & 21.26 & 20.57 & 19.43 & 20.10 & 23.34 & 23.04 & 22.21 & \underline{25.53} & 24.14 & 21.55 & 21.63 & 22.07 & 6.89 & 6.83 & 28.79 & 12.46 & 9.29 & 19.38 & 16.60 & 17.57 & 9.32 & 8.76 & 11.70 & 13.42\\
S3PO-GS \cite{cheng2025s3pogs} & 20.32 & 19.78 & -- & 20.73 & 22.41 & 23.40 & 22.67 & 25.30 & 22.24 & 22.07 & 19.74 & 21.87 & 7.43 & 10.09 & -- & 17.94 & 5.70 & 7.83 & 10.04 & 5.92 & 7.50 & 5.10 & 7.22 & 8.48\\
WildGS-SLAM \cite{zheng2025wildgsslam} & 23.35 & 20.42 & 21.88 & 17.72 & 24.77 & 22.70 & 21.76 & 25.23 & 24.33 & 16.70 & 20.67 & 21.77 & \underline{2.96} & \underline{4.95} & 6.33 & 8.46 & \underline{4.62} & 2.74 & 5.29 & \underline{4.77} & \textbf{1.35} & \textbf{1.70} & \underline{2.66} & \underline{4.17}\\
4DTAM \cite{matsuki20254dtam} & \underline{27.07} & 23.80 & \underline{24.26} & 23.24 & 25.39 & \underline{25.35} & \underline{25.50} & 22.61 & \underline{27.60} & \underline{24.48} & 25.23 & \underline{24.96} & 6.20 & 10.68 & 28.87 & \underline{5.30} & 10.87 & 5.18 & 11.92 & 15.55 & 9.66 & 5.37 & 12.06 & 11.06\\
EndoGSLAM \cite{wang2024endogslam} & 17.99 & 13.32 & 15.87 & 14.98 & 18.22 & 14.57 & 15.11 & 16.74 & 18.66 & 14.87 & 14.88 & 15.93 & 7.64 & 10.86 & 26.58 & 16.72 & 11.04 & 18.75 & 27.20 & 14.34 & 23.49 & 22.45 & 20.38 & 18.13\\
Endo-2DTAM \cite{huang2025advancing} & 13.88 & 12.03 & 12.24 & 9.98 & 11.81 & 12.34 & 13.39 & 13.08 & 14.28 & 12.54 & 12.53 & 12.56 & 7.11 & 10.04 & 26.86 & 39.21 & 10.58 & 19.05 & 23.35 & 15.50 & 17.44 & 22.15 & 21.92 & 19.38\\
DDS-SLAM \cite{shan2024ddsslam} & 18.68 & 16.00 & 14.87 & 13.52 & 18.65 & 17.11 & 17.58 & 19.16 & 18.23 & 17.34 & 19.45 & 17.33 & 7.30 & 9.73 & 31.11 & 24.33 & 5.81 & 9.34 & 15.94 & 14.92 & 16.30 & 12.11 & 9.11 & 14.18\\
Track2Map \cite{song2026track2map} & 24.99 & \underline{24.55} & 23.98 & \underline{23.38} & \underline{25.47} & 24.45 & 19.13 & 23.83 & 23.74 & 23.38 & \underline{26.02} & 23.90 & 6.36 & 6.41 & \textbf{4.55} & 9.00 & 8.65 & \underline{2.56} & \textbf{3.75} & 6.66 & 3.13 & 6.77 & 5.63 & 5.77\\
\midrule
EndoChrono (ours) & \textbf{31.22} & \textbf{28.09} & \textbf{28.38} & \textbf{26.92} & \textbf{28.06} & \textbf{28.65} & \textbf{28.66} & \textbf{30.62} & \textbf{33.74} & \textbf{28.14} & \textbf{29.47} & \textbf{29.27} & \textbf{2.81} & \textbf{3.60} & \underline{5.18} & \textbf{4.57} & \textbf{3.59} & \textbf{1.99} & \underline{3.94} & \textbf{4.07} & \underline{1.44} & \underline{2.18} & \textbf{2.53} & \textbf{3.26}\\
\bottomrule
\end{tabular}
\vspace{-12pt}\end{table*}

\subsection{Sequential Window Optimization and Final Refinement}
\label{sec:optimization}
\runin{Sequential Window Optimization}
When a new keyframe $k$ enters $\mathcal{W}$, Gaussian maintenance (Section~\mbox{\ref{sec:anchor}}) periodically prunes and splits Gaussians before seeding under-covered regions, and window optimization then alternates pose and scene updates over $\mathcal{W}$. The pose step refines window poses with the scene fixed, using the photometric and depth terms \eqref{eq:pose_terms} and rigidity-weighted flow terms \eqref{eq:flow} between adjacent keyframes. With poses fixed, the scene step updates the Gaussian parameters $\mathcal{G}=\{\mathbf{x}_i,\mathbf{q}_i,\boldsymbol{\ell}_i,o_i,\mathbf{c}_i,\eta_i\}$, active motion-residual coefficients $\mathbf{u}$, and MLP weights $\theta$:
\begin{equation}
\argmin_{\mathcal{G},\,\mathbf{u},\,\theta}\sum_{v\in\mathcal{W}\cup\mathcal{H}}\bigl(\lambda_{c}L_{\mathrm{rgb}}^{v}+\lambda_{d}L_{\mathrm{d}}^{v}\bigr)+\lambda_{f}L_{\mathrm{flow}}+L_{\mathrm{reg}},
\label{eq:scene_obj}
\end{equation}
where $\mathcal{H}$ is a random set of earlier keyframes outside $\mathcal{W}$ that keeps the window fit consistent with past views, and $\lambda_f$ weights the flow term. For each view $v$, $L_{\mathrm{rgb}}^{v}$ combines $L_1$ and structural dissimilarity over all valid pixels, including the saturated highlights excluded from $E_{\mathrm{rgb}}$, and $L_{\mathrm{d}}^{v}$ averages the noise-scaled Huber loss \eqref{eq:depth_huber}.

Because photometric supervision weakly constrains tangential motion on low-texture tissue surfaces, $L_{\mathrm{flow}}$ supervises Gaussian motion from $t_s$ to $t_k$ with $\mathbf{F}_{s\to k}$ \cite{guo2025motionaware}, where $s$ is the keyframe to which the new keyframe $k$ was registered. Alpha-blending the squared difference between each Gaussian's projected 2D displacement across $(t_s,t_k)$ and $\mathbf{F}_{s\to k}(\mathbf{p})$ on keyframe $s$ gives the expected squared error $\bar{\epsilon}_\mathbf{p}^2$, penalized with a robust Cauchy loss:
\begin{equation}
L_{\mathrm{flow}}=\frac{\sum_\mathbf{p}\tilde{\omega}_\mathbf{p}\log\!\Bigl(1+\dfrac{\bar{\epsilon}_\mathbf{p}^2}{2\nu_\mathbf{p}^2}\Bigr)}{\sum_\mathbf{p}\tilde{\omega}_\mathbf{p}},
\label{eq:flow_scene}
\end{equation}
where $\tilde{\omega}_\mathbf{p}$ selects valid pixels with forward-backward-consistent flow and $\nu_\mathbf{p}^2$ grows with the flow magnitude and its forward-backward error. $L_{\mathrm{flow}}$ updates only $f_\theta$, holding $\mathbf{r}_i(t)$ fixed inside the predicted displacements so that coherent tissue motion enters the shared field rather than local residuals. The regularizer $L_{\mathrm{reg}}$ promotes quasi-isometric tissue motion via as-rigid-as-possible, bending, and strain priors \cite{lamarca2021defslam} and earlier-keyframe displacement consistency, alongside surfel isotropy, size, and depth-normal consistency terms.

\runin{Final Refinement}
Following MonoGS \cite{matsuki2024gaussian} and 4DTAM \cite{matsuki20254dtam}, we leverage a lightweight final refinement after the last frame. With camera poses and the number of Gaussians fixed, it minimizes the photometric and depth terms of \eqref{eq:scene_obj} on keyframes drawn uniformly from the full sequence, updating $\mathcal{G}$, $\theta$, and the radiance residuals $\mathbf{w}_{ij}$.
\space
\section{Experiments}
\label{sec:experiments}

\subsection{Experimental Setup}
\label{sec:setup}

\begin{figure*}[p]
\centerline{\includegraphics[scale=0.5]{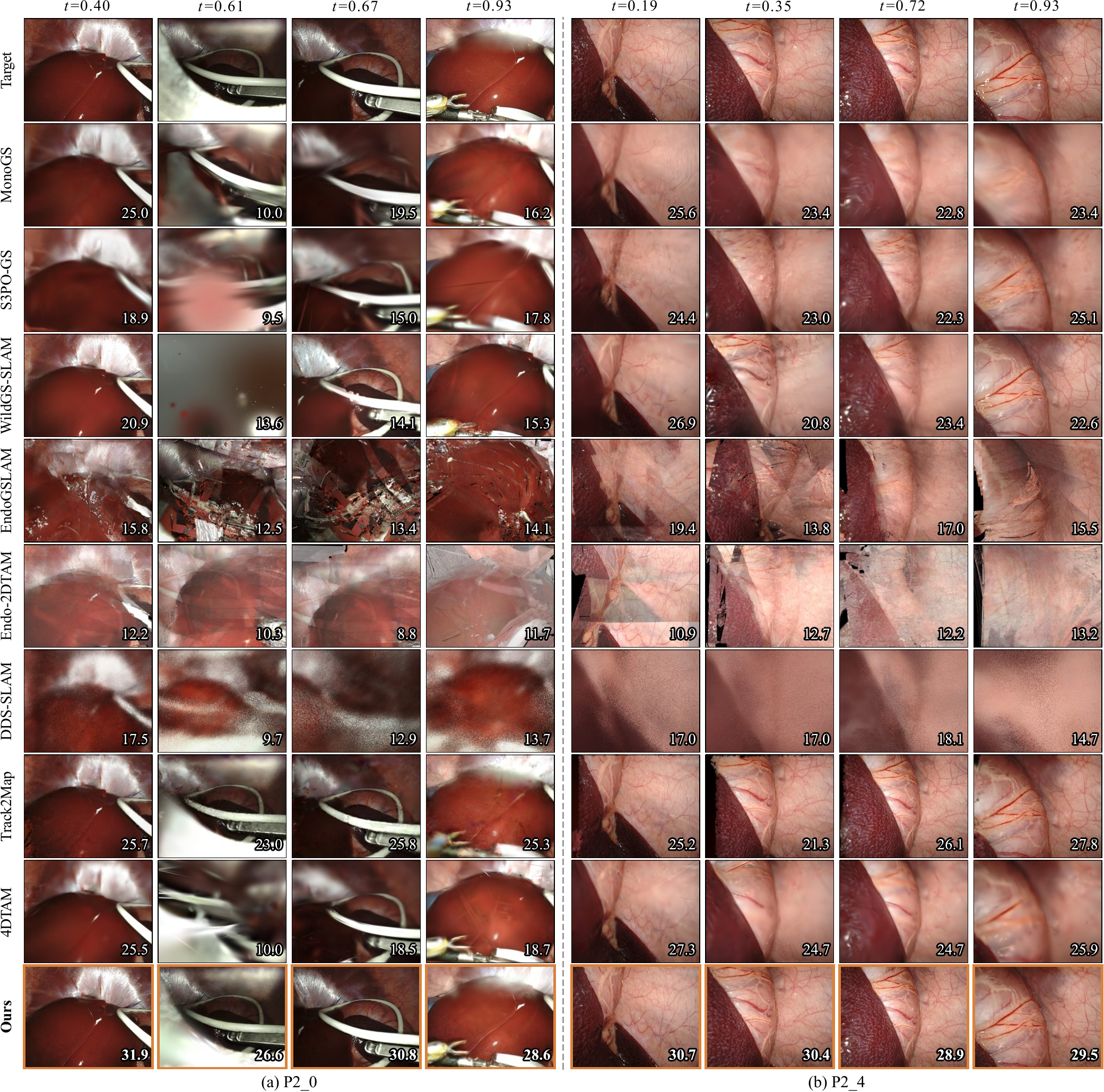}}
\caption{Rendering results on StereoMIS (a) P2\_0, with a moving tube and instruments, and (b) P2\_4, with a deforming tissue fold. Each column shows a target test view (top) at normalized time $t$ (fraction of the sequence elapsed) and each method's rendering at its estimated pose, labeled with its PSNR (dB).}
\label{fig:qual_baselines}
\end{figure*}

\begin{table*}[p]
\caption{Test-View Rendering Quality on EndoNeRF and SurgTAP-3D. ``--'': the method fails on this sequence.}
\label{tab:other_datasets}
\centering
\setlength{\tabcolsep}{5pt}
\renewcommand{\arraystretch}{1.0}
\scriptsize
\begin{tabular}{@{}lccccccccc@{}}
\toprule
 & \multicolumn{3}{c}{EndoNeRF \emph{pulling}} & \multicolumn{3}{c}{EndoNeRF \emph{cutting}} & \multicolumn{3}{c}{SurgTAP-3D}\\
\cmidrule(lr){2-4}\cmidrule(lr){5-7}\cmidrule(l){8-10}
Method & PSNR (dB)$\uparrow$ & SSIM$\uparrow$ & LPIPS$\downarrow$ & PSNR (dB)$\uparrow$ & SSIM$\uparrow$ & LPIPS$\downarrow$ & PSNR (dB)$\uparrow$ & SSIM$\uparrow$ & LPIPS$\downarrow$\\
\midrule
MonoGS \cite{matsuki2024gaussian} & 21.78 & 0.793 & 0.473 & 23.30 & 0.774 & 0.442 & 22.65 & 0.753 & 0.253\\
S3PO-GS \cite{cheng2025s3pogs} & 16.53 & 0.758 & 0.738 & 16.65 & 0.691 & 0.774 & 21.66 & 0.726 & 0.409\\
WildGS-SLAM \cite{zheng2025wildgsslam} & -- & -- & -- & 22.30 & 0.767 & 0.612 & 22.38 & 0.761 & 0.278\\
4DTAM \cite{matsuki20254dtam} & \underline{26.90} & \underline{0.835} & 0.366 & \underline{27.45} & 0.837 & 0.338 & \underline{26.97} & \underline{0.834} & 0.224\\
EndoGSLAM \cite{wang2024endogslam} & 17.92 & 0.667 & 0.541 & 16.78 & 0.568 & 0.562 & 17.14 & 0.574 & 0.379\\
Endo-2DTAM \cite{huang2025advancing} & 15.11 & 0.631 & 0.586 & 15.89 & 0.652 & 0.489 & 14.22 & 0.557 & 0.347\\
DDS-SLAM \cite{shan2024ddsslam} & 18.41 & 0.220 & 1.053 & 18.45 & 0.321 & 0.993 & 20.08 & 0.455 & 0.669\\
Track2Map \cite{song2026track2map} & 22.10 & 0.832 & \underline{0.228} & 22.44 & \underline{0.869} & \textbf{0.148} & 26.78 & 0.831 & \underline{0.135}\\
\midrule
EndoChrono (ours) & \textbf{29.91} & \textbf{0.895} & \textbf{0.181} & \textbf{30.68} & \textbf{0.893} & \underline{0.191} & \textbf{28.53} & \textbf{0.871} & \textbf{0.115}\\
\bottomrule
\end{tabular}
\end{table*}

\begin{figure*}[!t]
\centerline{\includegraphics[scale=0.5]{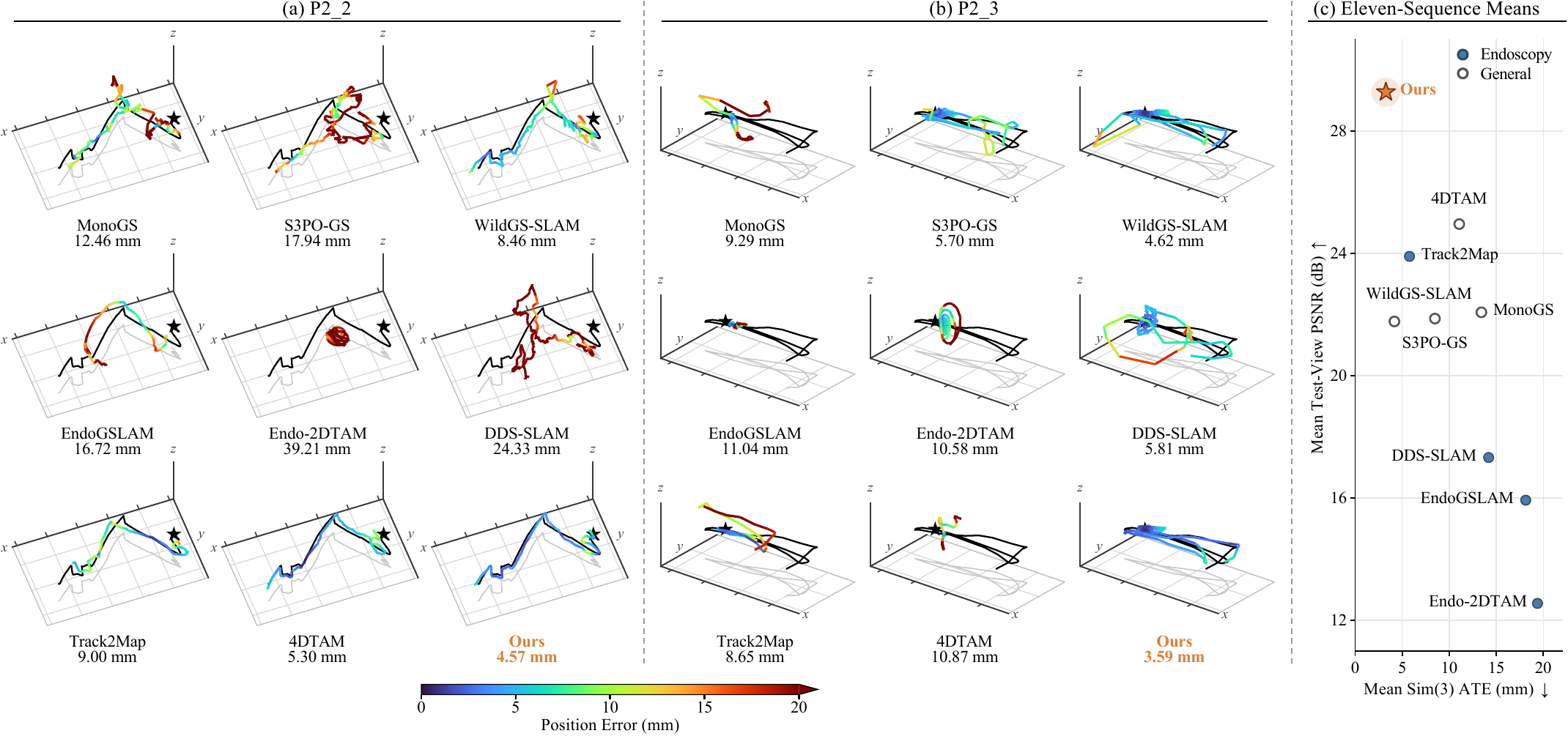}}
\caption{(a), (b) Sim(3)-aligned camera trajectories on StereoMIS P2\_2 and P2\_3, colored by position error, showing ground truth (black), its floor projection (gray), the start (star), and Sim(3) ATE beneath each method. (c) Mean test-view PSNR versus mean Sim(3) ATE on StereoMIS.}
\label{fig:traj}
\end{figure*}

\begin{figure*}[!t]
\centerline{\includegraphics[scale=0.5]{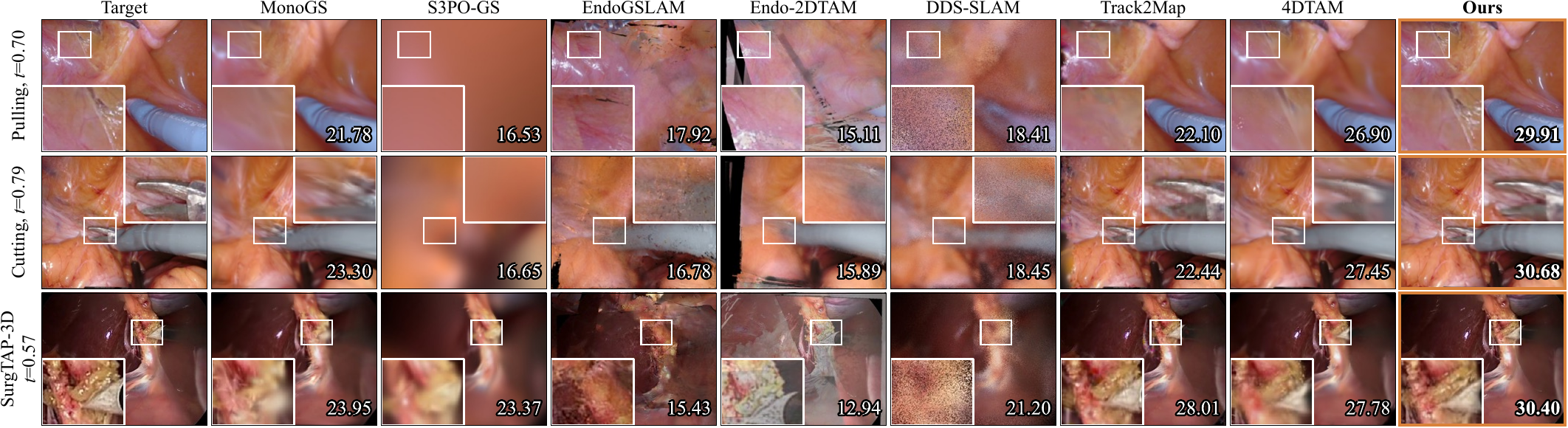}}
\caption{Rendering results on EndoNeRF \emph{pulling} and \emph{cutting} and a SurgTAP-3D clip at normalized time $t$. Insets enlarge the boxed vessels, instrument tip, and dissected fat. Values give mean test-view PSNR (dB) per sequence or clip. WildGS-SLAM is omitted because it fails on \emph{pulling}.}
\label{fig:other_datasets}
\end{figure*}

\runin{Datasets}
The public release of StereoMIS \cite{hayoz2023learning} contains 11 in vivo porcine endoscopic videos across three subjects, with ground-truth camera poses from robot kinematics. We compare methods on one 640$\times$512 sequence per video (P1, P2\_0--P2\_8, and P3). EndoNeRF \cite{wang2022neural} provides two 640$\times$512 robotic prostatectomy sequences, \emph{pulling} and \emph{cutting}. SurgTAP-3D \cite{guo2026surgtap3d} is a large-scale in vivo surgical video dataset with camera intrinsics, depth, and instrument masks recovered from uncalibrated monocular video. From it, we curate nine laparoscopic clips of cholecystectomy and gastric bypass to test monocular laparoscopy. As is common in RGB-D endoscopic reconstruction \cite{wang2024endogslam, huang2025advancing}, all sequences provide RGB-D input, with depth from FoundationStereo \cite{wen2025foundationstereo} on StereoMIS and EndoNeRF and from SurgTAP-3D annotations.

\runin{Protocol and Metrics}
Following the standard protocol of Gaussian splatting \cite{kerbl20233d} and pose-free endoscopic reconstruction \cite{wang2024endogslam, huang2025advancing}, every eighth processed frame serves as a test view for all methods, and its pose is estimated sequentially without updating the scene. Rendering quality is evaluated on test views and on training views using PSNR, structural similarity (SSIM), and learned perceptual image patch similarity (LPIPS). These metrics evaluate the entire view on EndoNeRF, including moving instruments and image borders, and tissue pixels outside annotated instruments on StereoMIS and SurgTAP-3D, excluding invalid and saturated pixels. On StereoMIS, camera trajectories are evaluated against ground truth via root-mean-square ATE after Sim(3) and metric SE(3) alignment, and by frame-to-frame relative pose error (RPE). Best results are in bold and second best underlined.

\runin{Compared Methods and Settings}
We compare against eight sequential pose-free baselines: four for general scenes (MonoGS \cite{matsuki2024gaussian}, S3PO-GS \cite{cheng2025s3pogs}, WildGS-SLAM \cite{zheng2025wildgsslam}, and 4DTAM \cite{matsuki20254dtam}) and four for endoscopy (EndoGSLAM \cite{wang2024endogslam}, Endo-2DTAM \cite{huang2025advancing}, DDS-SLAM \cite{shan2024ddsslam}, and Track2Map \cite{song2026track2map}). All baselines run from official code with default settings, native final refinement where applicable (Table~\ref{tab:sota}), and the same depth maps as EndoChrono for RGB-D inputs; no method takes instrument masks as input. Track2Map, which keeps no past state, is adapted to render each training and test view when processed. S3PO-GS fails on StereoMIS P2\_1 and is averaged over the other ten sequences, WildGS-SLAM fails on EndoNeRF \emph{pulling}, and each is averaged over the six SurgTAP-3D clips it completes, on all of which EndoChrono attains higher PSNR. Known-pose methods \cite{yang2024deform3dgs, huang2024endo4dgs} optimize all frames offline and are not compared.\looseness=-1

For EndoChrono, we set $\lambda_c=0.9$, $\lambda_d=0.1$, $\lambda_f=0.01$, and $\gamma=0.03$. Training frames serve as keyframes, the sliding window $\mathcal{W}$ holds eight keyframes, and the knot spacing $h$ in \eqref{eq:residual}, shared by both residuals, is four processed frames, so that nearby frames share coefficients while spline updates stay local in time. All datasets share these temporal settings. Adam learning rates are $8\times10^{-4}$ for $f_\theta$ and 0.05 for opacities and temporal widths. On one NVIDIA A100 GPU, EndoChrono renders at 48 frames per second.

\subsection{Comparison Study}
\label{sec:comparison}
\runin{Rendering Quality on StereoMIS}
In Tables~\ref{tab:sota} and \ref{tab:sota_perclip}, EndoChrono achieves the highest test-view PSNR and SSIM on every StereoMIS sequence and the lowest mean LPIPS. Its mean PSNR of 29.27~dB exceeds the strongest baseline in PSNR, 4DTAM (24.96~dB), by 4.31~dB (two-sided Wilcoxon signed-rank test, $p<0.001$).

This margin reflects how each method family handles nonrigid surgical scenes (Fig.~\ref{fig:qual_baselines}). Static-scene methods (MonoGS, S3PO-GS, EndoGSLAM, and Endo-2DTAM) fuse distinct tissue states into one rigid scene model, causing ghosting, tearing, and blurred vessels. WildGS-SLAM treats moving regions as distractors, stabilizing camera poses at the cost of blur or dark artifacts where tissue and instruments move. DDS-SLAM over-smooths fine tissue texture. Track2Map retains only its latest state, leaving uncovered borders black on P2\_4 and smearing moving instruments on P2\_0. 4DTAM models scene deformation but blurs fine vessels (Fig.~\ref{fig:teaser}(b)) and instrument boundaries in earlier states under a shared deformation field and one time-invariant opacity per Gaussian. This gap persists on training views, whose poses are optimized jointly with the scene (23.22 versus 31.01~dB for EndoChrono). By anchoring each Gaussian to its fixed creation time, EndoChrono keeps instrument boundaries and underlying tissue sharp on P2\_0 and preserves the vessel pattern on P2\_4, attaining the highest PSNR on every displayed test view by up to 6.2~dB.

This advantage holds even before final refinement. As is common practice, MonoGS, S3PO-GS, WildGS-SLAM, and 4DTAM apply a final refinement (Table~\ref{tab:sota}), raising their mean test-view PSNR by 2.40 to 5.20~dB. Before its own refinement, EndoChrono already reaches 26.76~dB and surpasses every baseline's final mean on all three test-view metrics. Its PSNR exceeds refined 4DTAM on ten of the 11 sequences and unrefined 4DTAM on all 11, by 4.89~dB on average. Its lightweight refinement uses only 2,500 view renderings versus 10,000 for 4DTAM and holds poses fixed, leaving ATE and~RPE unchanged.

\runin{Camera Pose Estimation on StereoMIS}\label{sec:pose}Since the reconstruction relies on the estimated poses, we also evaluate them: EndoChrono attains the lowest mean Sim(3) ATE (3.26~mm) while reconstructing the complete dynamic scene (Tables~\ref{tab:sota} and \ref{tab:sota_perclip}). Among the baselines, accurate poses and faithful rendering do not coincide (Fig.~\ref{fig:traj}(c)): unfiltered static-scene methods drift under tissue deformation (8.48--19.38~mm), 4DTAM, the baseline with the highest PSNR, reaches 11.06~mm, and WildGS-SLAM (4.17~mm) and Track2Map (5.77~mm) drift less but discard moving regions or past states. EndoChrono resolves this trade-off, achieving lower Sim(3) ATE than 4DTAM on all 11 sequences and Track2Map on nine while exceeding WildGS-SLAM by 7.50~dB in PSNR.

Its trajectory accuracy is also the most consistent (Fig.~\ref{fig:traj}(a), (b)): Sim(3) ATE stays within 1.44--5.18~mm across all 11 sequences, whereas WildGS-SLAM and Track2Map peak at 8.46 and 9.00~mm. With the metric scale of the input depth preserved, its SE(3) ATE rises only to 3.52~mm (versus 7.90~mm for Track2Map and 16.57~mm for 4DTAM), and its RPE (0.91~mm, 0.54$^\circ$) is the lowest overall.

\runin{Results on EndoNeRF and SurgTAP-3D}\label{sec:other_datasets}EndoChrono likewise achieves the highest test-view PSNR and SSIM on EndoNeRF and SurgTAP-3D (Table~\ref{tab:other_datasets}). On EndoNeRF, it exceeds the strongest baseline in PSNR, 4DTAM, by 3.01~dB on \emph{pulling} (29.91~dB) and 3.23~dB on \emph{cutting} (30.68~dB), with the best SSIM on both and the best LPIPS on \emph{pulling}. Qualitatively, it preserves microvessels on \emph{pulling} and the instrument tip on \emph{cutting} that 4DTAM blurs and static baselines smear (Fig.~\ref{fig:other_datasets}). On SurgTAP-3D, EndoChrono completes all nine clips and ranks first in all three mean metrics, exceeding 4DTAM by 1.56~dB in PSNR (28.53~dB) while keeping the hook electrode and dissected fat sharp.

\subsection{Ablation Study}
\label{sec:ablation}
Table~\ref{tab:components} ablates each component on StereoMIS P1, where instruments move across deforming tissue. The upper part of the table adds one component per row.

\begin{table}[!t]
\caption{Component Ablation of EndoChrono on StereoMIS P1}
\label{tab:components}
\centering
\setlength{\tabcolsep}{3pt}
\scriptsize
\begin{tabular*}{\columnwidth}{@{\extracolsep{\fill}}ccccccc@{}}
\toprule
\multirow[b]{2}{*}{\begin{tabular}{@{}c@{}}Motion\\residual\end{tabular}} & \multirow[b]{2}{*}{\begin{tabular}{@{}c@{}}Temporal\\visibility\end{tabular}} & \multirow[b]{2}{*}{\begin{tabular}{@{}c@{}}Final\\refinement\end{tabular}} & \multirow[b]{2}{*}{\begin{tabular}{@{}c@{}}Radiance\\residual\end{tabular}} & \multicolumn{3}{c}{Test views}\\
\cmidrule(l){5-7}
 & & & & PSNR (dB)$\uparrow$ & SSIM$\uparrow$ & LPIPS$\downarrow$\\
\midrule
\checkmark & $\times$ & $\times$ & $\times$ & 25.66 & 0.845 & 0.320\\
\checkmark & \checkmark & $\times$ & $\times$ & 28.47 & 0.868 & 0.263\\
\checkmark & \checkmark & \checkmark & $\times$ & 30.61 & 0.892 & 0.227\\
\checkmark & \checkmark & \checkmark & \checkmark & \textbf{31.22} & \textbf{0.897} & \textbf{0.218}\\
\midrule
\multicolumn{2}{c}{Rigid-flow term} & \multicolumn{2}{c}{Rigidity weight} & Sim(3) ATE (mm)$\downarrow$ & \multicolumn{2}{c}{SE(3) ATE (mm)$\downarrow$}\\
\midrule
\multicolumn{2}{c}{$\times$} & \multicolumn{2}{c}{\checkmark} & 6.1 & \multicolumn{2}{c}{18.2}\\
\multicolumn{2}{c}{\checkmark} & \multicolumn{2}{c}{$\times$} & 5.3 & \multicolumn{2}{c}{5.4}\\
\multicolumn{2}{c}{\checkmark} & \multicolumn{2}{c}{\checkmark} & \textbf{2.8} & \multicolumn{2}{c}{\textbf{3.0}}\\
\bottomrule
\end{tabular*}
\end{table}

\begin{figure}[!t]
\centerline{\includegraphics[scale=0.5]{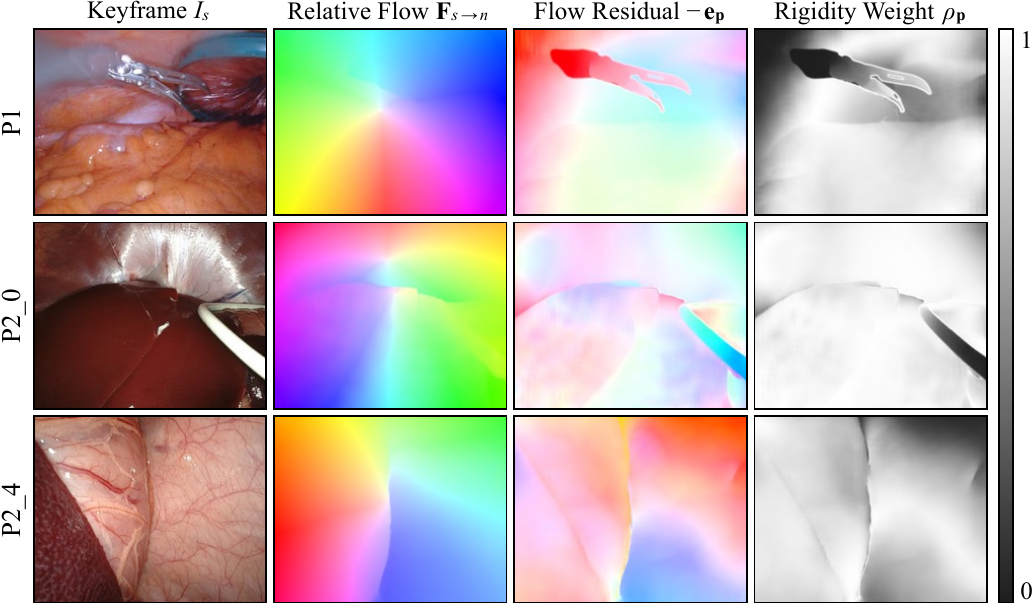}}
\caption{Rigidity weighting on StereoMIS. Subtracting the rigid flow of the coarse pose $T^{(1)}$ from the observed flow $\mathbf{F}_{s\to n}$ leaves the flow residual $-\mathbf{e}_\mathbf{p}$. Flow is color-coded by direction (hue) and magnitude (saturation), normalized per image, with the observed flow shown relative to the frame's median. An instrument, a tube, and deforming tissue stand out in the residual and receive a low rigidity weight $\rho_\mathbf{p}$.}
\label{fig:rigidity}
\end{figure}

\runin{Time-Anchored Surface Gaussians}
Time anchoring preserves early tissue states. Compared with a variant trained with a time-invariant opacity, temporal visibility support raises P1 test-view PSNR from 25.66 to 28.47~dB before final refinement and from 30.03 to 31.22~dB after it. Across 11 clips, one per video, temporal visibility improves mean test-view PSNR in every third of every clip at both stages, with mean gains of 2.82~dB before refinement and 1.24~dB after. The mean gain is largest on the earliest views, which later keyframes otherwise overwrite: before refinement, the first, middle, and last thirds of test views average 27.82, 27.06, and 25.45~dB versus 24.20, 23.87, and 23.65~dB without temporal visibility, with gains of 1.4, 1.3, and 1.1~dB after refinement. On P2\_7, replacing the anchor-referenced deformation \eqref{eq:barw} with $f_\theta(\mathbf{x}_i,t)$ itself lowers test-view PSNR after final refinement from 33.74 to 29.54~dB.

\runin{Local Residuals and Final Refinement}
Final refinement and the local radiance residual fitted within it raise P1 test-view PSNR from 28.47 to 31.22~dB. Without the residual, refinement reaches 30.61~dB. Removing the local motion residual from the second row lowers PSNR to 27.10~dB and raises LPIPS to 0.284.

\runin{Deformation-Aware Camera Pose Estimation}
On P1, both the rigid-flow term and the rigidity weight improve trajectory accuracy. Removing the rigid-flow term from \eqref{eq:pose_obj} raises Sim(3) ATE from 2.8 to 6.1~mm and metric SE(3) ATE from 3.0 to 18.2~mm, showing that it constrains both trajectory shape and metric scale. Disabling the rigidity weight, so that moving instruments and deforming tissue enter pose estimation at full weight, raises Sim(3) ATE to 5.3~mm (Fig.~\ref{fig:rigidity}).
\space
\section{Conclusion}
\label{sec:conclusion}
We presented EndoChrono, a pose-free sequential 4D reconstruction method for endoscopic video that preserves earlier tissue states under sequential updates, with camera pose estimation that down-weights tissue and instrument motion. Time-anchored surface Gaussians and local residuals that vanish at each anchor time preserve earlier tissue states and capture transient local changes, with temporal visibility support raising test-view PSNR across all 11 StereoMIS videos both before and after final refinement. Across all three datasets, EndoChrono achieves the highest test-view PSNR and SSIM, exceeding the strongest baseline in PSNR by 4.31~dB on StereoMIS, where its deformation-aware camera pose estimation also attains the lowest mean and worst-case Sim(3) ATE (3.26 and 5.18~mm) while preserving the metric scale of the input depth. Because it reconstructs the deforming scene across observed times and recovers the endoscope trajectory from RGB-D endoscopic video without external tracking hardware, EndoChrono can support intraoperative navigation, augmented-reality registration of preoperative anatomy, and postoperative analysis of tissue changes. The local splines use one knot spacing for both slow tissue drift and rapid instrument-induced deformation, and tissue motion during occlusion is inferred from surrounding observations. Future work will adapt the knot spacing to tissue motion, integrate time anchoring into other sequential methods built on a shared deformation field, compress Gaussians whose temporal visibility supports have contracted, and handle long occlusions, large topological changes, severe smoke, and bleeding.
\space

\IEEEtriggeratref{33}

\end{document}